%% file: main.tex
\documentclass[letterpaper]{article} %
\usepackage{aaai2027}  %
\usepackage[hyphens]{url}  %
\usepackage{graphicx} %
\usepackage{natbib}  %
\usepackage{caption} %
\usepackage{subcaption}
\usepackage{algorithm}
\usepackage{algorithmic}
\DeclareCaptionStyle{ruled}{labelfont=normalfont,labelsep=colon,strut=off}
\usepackage{booktabs}

\usepackage{amsmath}

\usepackage{xspace}
\newcommand{\methodname}{HydraLTV\xspace}
\makeatletter
\let\originalfnsymbol\@fnsymbol
\renewcommand{\@fnsymbol}[1]{%
  \ifnum#1=1\relax
    \originalfnsymbol{2}%
  \else\ifnum#1=2\relax
    \originalfnsymbol{1}%
  \else
    \originalfnsymbol{#1}%
  \fi\fi
}
\makeatother
\title{HydraLTV: Heterogeneous Behavior-Conditioned Diffusion for Lifetime Value Prediction in Ride-Hailing Platforms}
\author{
Chenyu Lu\textsuperscript{\rm 1}\equalcontrib,
Zhihui Li\textsuperscript{\rm 1}\equalcontrib,
Song Zhang\textsuperscript{\rm 2},
Liqiang Dong\textsuperscript{\rm 2},
Yingbing Wu\textsuperscript{\rm 2},
Ningning Ding\textsuperscript{\rm 1,3}\corresponding
}
\affiliations{
\textsuperscript{\rm 1}The Hong Kong University of Science and Technology (Guangzhou)\\
\textsuperscript{\rm 2}Independent Researcher\\
\textsuperscript{\rm 3}State Key Laboratory of Internet of Things for Smart City (University of Macau), University of Macau\\
clu800@connect.hkust-gz.edu.cn, zli151@connect.hkust-gz.edu.cn, song.zhang028@gmail.com, skiyo@me.com, whereeveryouare@gmail.com,
ningningding@hkust-gz.edu.cn
}

\begin{document}

\maketitle
\begin{abstract}
Customer lifetime value (LTV) prediction over multiple time horizons is crucial 
for optimizing long-term user engagement and marketing strategies. 
However, existing LTV solutions typically rely on a limited number of static 
experts and treat different horizons as independent prediction tasks. 
Such approaches fall short in ride-hailing platforms due to two critical 
challenges: (i) diverse and heterogeneous user behaviors that exhibit a severe 
alignment mismatch with their LTVs (where similar behaviors can result in vastly 
different LTVs, and vice versa), and (ii) the difficulty of jointly modeling
multiple horizons whose different value scales and distributions create
optimization trade-offs.
To address these challenges, we propose \methodname, a novel heterogeneous 
behavior-conditioned diffusion framework for multi-horizon LTV prediction. 
Specifically, we design a heterogeneous context encoder that aligns intra-user 
cross-grained behaviors with inter-user similarities to learn unified 
user representations. 
Furthermore, we develop a hurdle-gated increment diffusion head that models 
multi-horizon LTV as a monotonic trajectory of non-negative increments, 
accurately characterizing the LTV distribution at each horizon while capturing
cross-horizon dependencies.
Extensive evaluation on two real-world datasets demonstrates 
that \methodname overall outperforms state-of-the-art baselines across 
all horizons, achieving an average reduction of $4.1\%$ in Normalized Mean 
Absolute Error (NMAE) over the strongest baseline.
\end{abstract}

\section{Introduction}
\label{sec:introduction}

Customer lifetime value (LTV)~\cite{gupta2006modeling,berger1998customer} prediction is an essential task across a wide range of applications,
such as e-commerce~\cite{cdsltv}, online games~\cite{expltv}, and advertising~\cite{adsnet,marfnet}.
Accurate multi-horizon LTV modeling aligns decisions with user behavior across lifecycle stages, driving higher engagement and return on investment (ROI)~\cite{engagementclv}.

\begin{figure}[t!]
\centering
\begin{subfigure}{\linewidth}
\centering
\includegraphics[width=\linewidth]{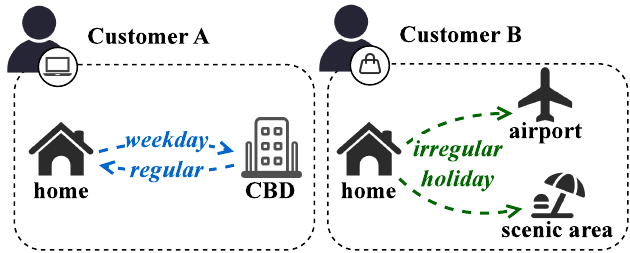}
\caption{Heterogeneous mobility demand.}
\label{fig:scenario-a}
\end{subfigure}
\medskip
\begin{subfigure}{\linewidth}
\centering
\includegraphics[width=0.9\linewidth]{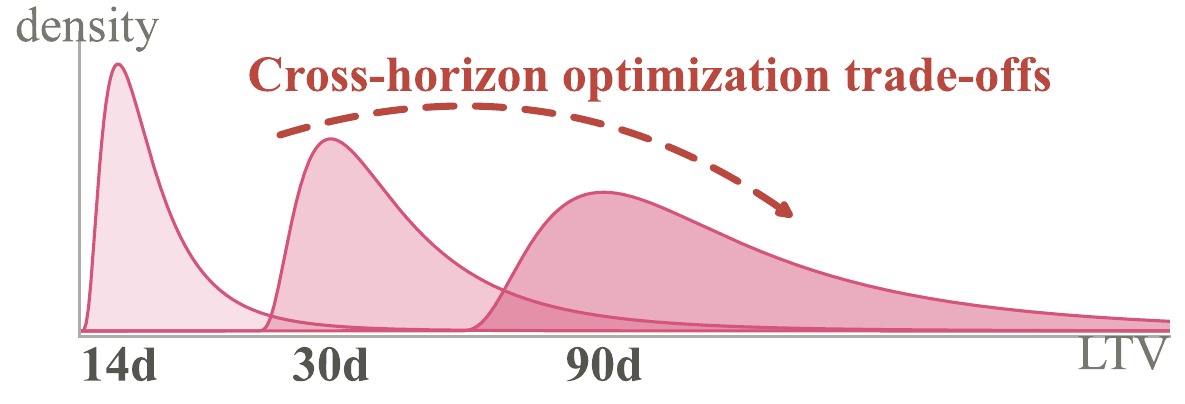}
\caption{Trade-offs among horizon-specific objectives.}
\label{fig:scenario-b}
\end{subfigure}
\caption{Two challenges of LTV prediction in ride-hailing platforms: 
(a) Users with distinct mobility patterns (e.g., routine commuters vs. scenic-area travelers) can attain similar LTV despite exhibiting completely different travel regions, purposes, and times.
(b) Cross-horizon optimization trade-offs: LTV distributions increase in scale
as the prediction horizon extends, complicating the joint optimization of
horizon-specific objectives.}
\label{fig:scenario}
\end{figure}

Despite the many advanced methodologies proposed in commercial scenarios, directly
deploying them on a ride-hailing platform remains challenging. As illustrated in
Figure~\ref{fig:scenario-a}, on the one hand,
users of a ride-hailing platform exhibit heterogeneous mobility patterns across different travel regions,
trip purposes, and travel times, making their behaviors difficult to model~\cite{deepmove}.
Users with similar LTV may exhibit entirely different travel behaviors.
On the other hand, user value accumulates over time as behavior evolves,
motivating LTV prediction at multiple horizons. As shown in
Figure~\ref{fig:scenario-b}, jointly predicting these horizons is challenging
because their targets are cumulatively dependent yet differ in scale and
distribution.

Current LTV studies have attempted to address these challenges from two directions. 
First, to model user heterogeneity, representative works~\cite{optdist,useltv,expltv} 
leverage Multi-gate Mixture-of-Experts (MMoE) architectures to route users 
through a fixed set of specialized expert networks via shared or task-specific 
gating mechanisms. However, ride-hailing behaviors are highly heterogeneous and 
multi-granular; such coarse-grained, static routing schemes struggle to capture 
fine-grained behavioral variations within a limited capacity of discrete experts. 
Second, to predict LTV across multiple horizons, existing methods typically resort to 
specialized optimization constraints to handle inter-horizon dependencies~\citep[e.g.,][]{odmn,grepo}. 
Although these 
strategies mitigate training imbalances and inter-task conflicts, they 
fundamentally treat multi-horizon prediction as a collection of disjoint tasks, 
thereby overlooking the intrinsic cumulative nature of user value over time. 
Moreover, horizon-wise objectives overlook dependencies within each user's
LTV trajectory, such as whether early-stage growth persists over time. These
limitations raise a core research question: \textit{How can we accurately 
predict multi-horizon user LTV from complex and heterogeneous mobility patterns?}

\textbf{Our Design.}
To address the aforementioned challenges, we propose \methodname, a novel 
heterogeneous behavior-conditioned diffusion framework tailored for multi-horizon 
user LTV prediction. 
Specifically, \methodname first introduces an intra-inter heterogeneous context 
encoder that integrates intra-user cross-grained behaviors and inter-user 
similarities into a unified user representation.
Conditioned on this representation, \methodname employs a hurdle-gated
increment diffusion head that generates monotone LTV trajectories while
modeling zero increments and cross-horizon dependencies.
Finally, a denoising diffusion implicit model (DDIM) sampler performs the iterative reverse denoising process,
jointly generating the value increments for all horizons and yielding a
monotone and consistent multi-horizon LTV trajectory.

Our contributions can be summarized as follows:
\begin{itemize}
    \item \textit{Fine-grained user representation learning.} To capture diverse
    and multi-granular user behavior patterns, we propose a heterogeneous context
    encoder that unifies intra-user behavioral contexts and inter-user knowledge
    drawn from comparable users' experience.
    \item \textit{Joint multi-horizon LTV modeling.} To accurately model
    horizon-specific LTV distributions and their cross-horizon dependencies, we
    propose a hurdle-gated increment diffusion mechanism that jointly generates
    non-negative LTV increments and yields monotone trajectories by construction.
    \item \textit{Extensive empirical evaluation.} Extensive experiments on
    real-world ride-hailing datasets show that
    \methodname overall outperforms state-of-the-art baselines across all
    horizons, reducing NMAE by $4.1\%$ on average over the strongest baseline.
\end{itemize}
 \section{Related Work}
\label{sec:related_work}

LTV prediction is a critical problem across various domains.
According to the optimization objectives, LTV prediction methods can be categorized into two types: single-horizon prediction and multi-horizon prediction.

\textbf{Single-Horizon Prediction}. 
In the early stage, traditional methods estimate LTV through statistical
analysis of user purchase behavior, such as recency, frequency, and
monetary (RFM) analysis~\cite{rfm}. Built on these findings, probabilistic Buy-Till-You-Die (BTYD)
models~\cite{btyd} were proposed to measure user value.
Powered by machine learning, tree-based ensemble models such as
XGBoost~\cite{xgboost} and Random Forest~\cite{cutler2012random} were later proposed,
while deep learning methods such as DeepFM~\cite{deepfm} and DCN~\cite{dcn,dcnv2}
further capture high-order feature interactions and achieve better performance.

As the LTV distribution is usually skewed, with most users contributing
little value and a few high-value ones dominating total revenue, recent methods
turn to explicitly modeling this distribution. ZILN~\cite{wang2019deepprobabilisticmodelcustomer} models its
zero-inflated and long-tailed nature, and ExpLTV~\cite{expltv} routes users to
dedicated experts with whale detection for online games. To further capture the
heterogeneity across users, OptDist~\cite{optdist} learns a user-specific
target distribution with an MoE architecture, and HiLTV~\cite{hiltv} adopts hierarchical
multi-distribution modeling.

However, both lines of work above are designed for a single fixed horizon: extending
them to multiple horizons requires either training a separate model per horizon
or attaching multi-head outputs, which ignores the dependence between horizons.
Moreover, hand-crafted interactions and a limited number of experts restrict
fine-grained user modeling. Predefined parametric distributions further limit
their ability to capture complex LTV patterns. In contrast, \methodname
captures fine-grained user heterogeneity and flexibly models multi-horizon LTV
distributions without predefined parametric assumptions.

\begin{figure*}[t]
\centering
    \includegraphics[width=\textwidth]{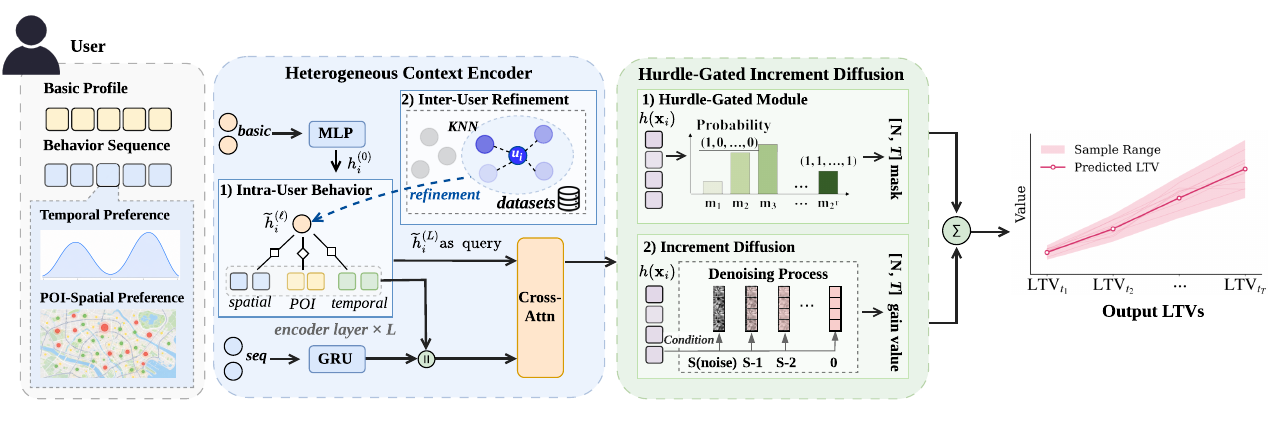}
\caption{Overview of \methodname. The heterogeneous context encoder integrates the profile with intra-user
behavioral contexts and inter-user refinement via offline-retrieved neighbors,
while a GRU captures
sequential trip information. Cross-attention then fuses these representations into
the condition vector $h(\mathbf{x}_i)$, which guides the hurdle-gated diffusion
head in generating non-negative value increments. Their cumulative sums produce
a monotone multi-horizon LTV trajectory.}
\label{fig:framework}
\end{figure*}

\textbf{Multi-Horizon Prediction}. 
Existing multi-horizon LTV methods coordinate predictions across horizons
through structural constraints or specialized objectives. Representative
strategies include ordered-dependency constraints in ODMN~\cite{odmn}, Pareto
optimization over correlated horizon-specific tasks in
GRePO-LTV~\cite{grepo}, and MMoE-based representation sharing with task-specific
dynamic towers in USE-LTV~\cite{useltv}.

However, these methods generally treat multi-horizon prediction as a multi-task
problem. They overlook the intrinsic relationship between horizons and leave the
cumulative evolution of LTV implicit. In contrast, \methodname models LTV
as an accumulation of non-negative value increments over successive time
intervals, explicitly capturing cross-horizon dependencies and yielding
monotone predictions by construction.
 \section{\methodname Design}
\label{sec:method}

\subsection{Problem Formulation}
\label{subsec:formulation}

Each user $i$ is represented by an input $\mathbf{x}_i$, which comprises a
basic user profile and a recent trip-behavior sequence. Let $y_i^{(t)}$
denote user $i$'s cumulative lifetime value from time $0$ to time $t$.
For $T$ ordered prediction horizons
$t_1<t_2<\cdots<t_T$, our goal is to learn a model
$f_\theta$ that jointly predicts the cumulative LTV trajectory
\begin{equation}
\widehat{\mathbf{y}}_i
=f_\theta(\mathbf{x}_i)
=\left[\hat{y}_i^{(t_1)},\ldots,\hat{y}_i^{(t_T)}\right].
\label{eq:problem_formulation}
\end{equation}
Here, $\hat{y}_i^{(t_k)}$ denotes the predicted value of
$y_i^{(t_k)}$ at the horizon $t_k$, and
$\widehat{\mathbf{y}}_i$ denotes the corresponding predicted trajectory.
 
\subsection{Framework Overview}

As shown in Figure~\ref{fig:framework}, \methodname consists of two key
components: the \textit{Heterogeneous Context Encoder} in \S~\ref{subsec:heterogeneous_encoder}, and the
\textit{Hurdle-Gated Increment Diffusion} head in \S~\ref{subsec:hurdle_diffusion}. \textit{The Heterogeneous Context Encoder} integrates the static profile,
point-of-interest (POI), temporal, and spatial behavior tokens, and offline-retrieved
comparable users into a unified user representation.
In parallel, a \textit{GRU}~\cite{gru} encodes the recent trip-behavior sequence. Based on the above representations,
\textit{User-Conditioned Cross-Attention} fuses both streams into a condition
vector $h(\mathbf{x}_i)$.
The \textit{Hurdle-Gated Increment Diffusion} head uses
$h(\mathbf{x}_i)$ to predict, for each interval $(t_{k-1},t_k]$,
whether new monetary value is generated and the corresponding monetary
increment. The end-to-end training procedure of \methodname is detailed in Appendix A.1.

\subsection{Heterogeneous Context Encoder}
\label{subsec:heterogeneous_encoder}
Starting from the basic profile $\mathbf{x}_i^{\mathrm{basic}}$, we obtain an
initial user state via an MLP encoder:
\begin{equation}\label{initialization}
h_i^{(0)} = \operatorname{MLP}(\mathbf{x}_i^{\mathrm{basic}}).
\end{equation}
This initial state is progressively refined through intra-user heterogeneous
message passing and inter-user attention, followed by user-conditioned
context fusion.

\textbf{Intra-user behavior}.
We organize each user $i$'s historical records into a user-centered heterogeneous
context graph, with three types of context nodes: POI, temporal, and spatial behaviors.
For each context type
$m\in\{\mathrm{poi},\mathrm{temp},\mathrm{spatial}\}$,
$\mathcal{N}_m(i)$ denotes the corresponding set of context nodes in user
$i$'s graph, as illustrated in Figure~\ref{fig:framework}. Each context node
$c\in\mathcal{N}_m(i)$ is connected to the user node $i$ by an edge $(i,c)$.
The edge attribute vector $\mathbf{e}_{ic}^{m}$ records user $i$'s
frequency and monetary statistics in context node $c$.

\begin{figure}[t]
    \centering
    \includegraphics[width=\linewidth]{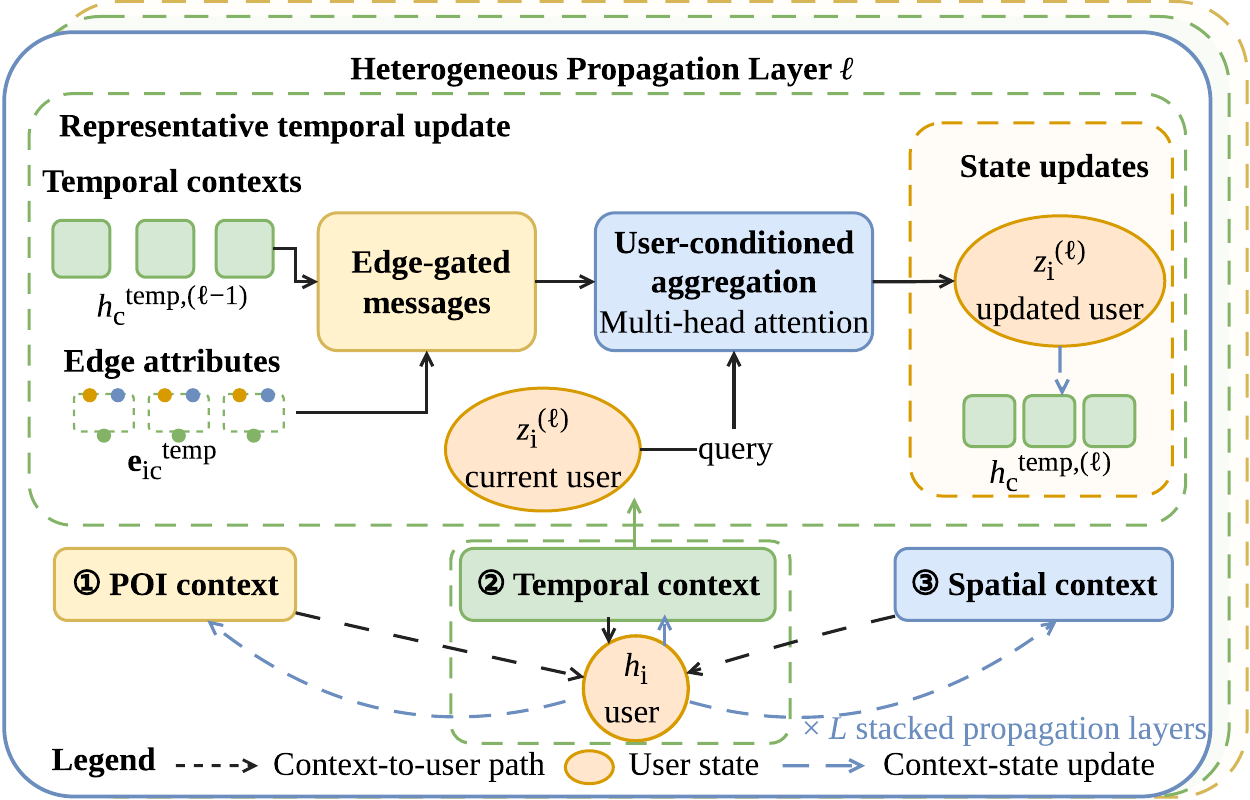}
    \caption{The intra-user behavior encoder. Each of the $L$
stacked layers aggregates edge-gated POI, temporal, and spatial messages through
user-conditioned multi-head attention.}
    \label{fig:placeholder}
\end{figure}
To progressively incorporate heterogeneous behavioral information, we stack
$L$ encoder layers. Each layer performs the intra-user propagation illustrated
in Figure~\ref{fig:placeholder}, followed by the inter-user refinement described below. Let $h_i^{(\ell)}$ and $\widetilde h_i^{(\ell)}$ denote the user states after intra-user propagation and subsequent inter-user refinement in layer  $\ell$, respectively. We initialize $\widetilde h_i^{(0)}=h_i^{(0)}$, where
$h_i^{(0)}$ is obtained from the basic profile in
\eqref{initialization}. Within layer $\ell$, the intra-user propagation starts
from $z_i^{(\ell)}=\widetilde h_i^{(\ell-1)}$,
and sequentially incorporates POI, temporal, and spatial behaviors.

\emph{Edge-gated messages.}
For each context type $m$ and node $c\in\mathcal{N}_m(i)$, we first construct
a context-to-user message:
\begin{equation}
r_{ic}^{m,(\ell)}
=
W_m^{(\ell)}h_c^{m,(\ell-1)}
\odot
\sigma\!\left(G_m^{(\ell)}\mathbf{e}_{ic}^{m}\right).
\label{eq:edge_gated_message}
\end{equation}
Here, $h_c^{m,(\ell-1)}$ is the layer $(\ell-1)$ state of type $m$ node $c$,
$W_m^{(\ell)}$ and $G_m^{(\ell)}$ are learnable projection matrices, and the
sigmoid $\sigma(\cdot)$ and element-wise product $\odot$ form a feature-wise
gate controlled by $\mathbf{e}_{ic}^{m}$.

\emph{User-conditioned aggregation.}
We collect the gated messages into
$
R_{i,m}^{(\ell)}
=
\left[
\bigl(r_{ic}^{m,(\ell)}\bigr)^{\top}
\right]_{c\in\mathcal{N}_m(i)}.
$
The current user state then attends to these messages:
\begin{equation}
a_{i,m}^{(\ell)}
=
\operatorname{MHA}_m^{(\ell)}
\left(
z_i^{(\ell)},
R_{i,m}^{(\ell)},
R_{i,m}^{(\ell)}
\right).
\label{eq:context_attention}
\end{equation}
In this cross-attention, $z_i^{(\ell)}$ is the query, while the gated context
messages are the keys and values. Thus, the aggregation emphasizes the
context nodes $c$ that are most relevant to the current user state $z_i^{(\ell)}$.

\emph{State updates.}
The aggregated context information updates the user state $z_i^{(\ell)}$, which is then
propagated back to the context nodes $c$:
\begin{equation}
\begin{aligned}
z_i^{(\ell)}
&\leftarrow
\operatorname{Dropout}
\left(
\operatorname{ReLU}
\left(z_i^{(\ell)}+a_{i,m}^{(\ell)}\right)
\right),\\
h_c^{m,(\ell)}
&=
\operatorname{Dropout}
\left(
\operatorname{ReLU}
\left(
h_c^{m,(\ell-1)}
+
U_m^{(\ell)}z_i^{(\ell)}
\right)
\right).
\end{aligned}
\label{eq:context_state_updates}
\end{equation}
The residual connections preserve previously learned information, while
$U_m^{(\ell)}$ injects the updated user information into each context-node
state. After processing POI, temporal, and spatial behaviors, we set
$h_i^{(\ell)}=z_i^{(\ell)}$. This state is updated after the
subsequent inter-user similarity refinement.

\textbf{Inter-user similarity}.
Users with similar behaviors often share underlying
preferences~\cite{wu2019socialgcnefficientgraphconvolutional,gnnsocial,adsnet}.
To leverage this cross-user information, we introduce an edge-aware inter-user
attention module. After each intra-user propagation layer, given user $i$'s
neighbors $v \in \mathcal{N}(i)$ and edge features $\mathbf{e}_{iv}$, the
module refines $h_i^{(\ell)}$ via gated residual aggregation:
\begin{equation}
\begin{aligned}
\alpha_{iv}^{(\ell)}
&=
\underset{v\in\mathcal{N}(i)}{\operatorname{softmax}}
\operatorname{MLP}
\left([h_i^{(\ell)},h_v^{(\ell)},\mathbf{e}_{iv}]\right),\\
\widetilde h_i^{(\ell)}
&=
h_i^{(\ell)}
+
\mathbf{g}_i^{(\ell)}
\odot
W
\sum_{v\in\mathcal{N}(i)}
\alpha_{iv}^{(\ell)}h_v^{(\ell)},
\end{aligned}
\label{eq:inter_user_update}
\end{equation}
where $h_v^{(\ell)}$ is neighbor $v$'s intra-user representation,
$\alpha_{iv}^{(\ell)}$ scores neighbor relevance, and the sigmoid gate
$\mathbf{g}_i^{(\ell)}$ adaptively controls the neighbor contribution based on
the target state, neighbor representations, and edge features. Note that this module is compatible with alternative user-graph constructions,
such as TF-IDF~\cite{li2026uptrec} or resource
allocation~\cite{delarue2024link}. As an efficient default for million-scale
platforms, we build an offline retrieve--rerank $k$NN graph inspired by
two-stage recommendation~\cite{covington2016deep} and meta-path
similarity~\cite{sun2011pathsim}. Specifically, RFM similarity retrieves
candidate neighbors, which are reranked by seven behavioral meta-path scores
(POI, temporal, spatial, and their combinations); these scores and the RFM
similarity form $\mathbf{e}_{iv}$, with full construction details in
Appendix~A.2.

\textbf{Context fusion}.
After layer $L$, we stack each behavior type's node states into
$\mathbf{H}_i^{m,(L)}=[(h_{c}^{m,(L)})^{\top}]_{c\in\mathcal{N}_m(i)}$
($m\in\{\mathrm{poi},\mathrm{temp},\mathrm{spatial}\}$) and concatenate
them with the GRU trip-sequence states $\mathbf{H}_i^{\mathrm{seq}}$ into
$\mathbf{C}_i=[\mathbf{H}_i^{\mathrm{poi},(L)};\,\allowbreak\mathbf{H}_i^{\mathrm{temp},(L)};\,\allowbreak\mathbf{H}_i^{\mathrm{spatial},(L)};\,\allowbreak\mathbf{H}_i^{\mathrm{seq}}]$.
The final refined state $\widetilde h_i^{(L)}$  attends over
$\mathbf{C}_i$ to produce the condition vector:
\begin{equation}
h(\mathbf{x}_i)
=
\operatorname{MHA}_{\mathrm{fusion}}
\left(
\widetilde h_i^{(L)},
\mathbf{C}_i,
\mathbf{C}_i
\right),
\label{eq:context_fusion}
\end{equation}
where $\widetilde h_i^{(L)}$ serves as the query, while $\mathbf{C}_i$
provides the keys and values. The resulting $h(\mathbf{x}_i)$ is the final
condition vector for LTV prediction.

\subsection{Hurdle-Gated Increment Diffusion}
\label{subsec:hurdle_diffusion}

In this subsection, we describe the design of our hurdle-gated increment
diffusion head, which converts the fused user representation
$h(\mathbf{x}_i)$ into non-negative value-increment trajectories.

\textbf{Model.}
We first reformulate multi-horizon user LTV prediction as conditional trajectory
generation rather than independent per-horizon regression. Following the
formulation in \S~\ref{subsec:formulation}, the cumulative LTV targets form the trajectory
$\mathbf{y}_i=[y_i^{(t_1)},y_i^{(t_2)},\ldots,y_i^{(t_T)}]$.
We rewrite this trajectory using increments between consecutive horizons:
\begin{equation}
\label{eq:increment}
\Delta_{i,k} = y_i^{(t_k)} - y_i^{(t_{k-1})}, \quad k = 1, \ldots, T,
\end{equation}
where $y_i^{(t_0)} = 0$, so that
$\Delta_i = [\Delta_{i,1}, \ldots, \Delta_{i,T}]$.
The LTV at each horizon is therefore recovered as
$y_i^{(t_k)}=\sum_{j=1}^{k}\Delta_{i,j}$. Non-negative increments yield the LTV trajectory satisfying
$y_i^{(t_1)}\le y_i^{(t_2)}\le \cdots \le y_i^{(t_T)}$.

To handle structural zeros, i.e., horizons in which a user generates no new
value, we use a binary gain mask to indicate whether user $i$ generates a
positive LTV increment during interval $k$, defined as
\begin{equation}
\label{eq:support}
\begin{aligned}
&m_{i,k} = \mathbf{1}[\Delta_{i,k} > 0], \\
&m_i = (m_{i,1},\ldots,m_{i,T}) \in \mathcal{G},
\quad \mathcal{G}:=\{0,1\}^{T}.
\end{aligned}
\end{equation}
Here, $m_i$ collects the gain indicators across all $T$ prediction intervals,
and $\mathcal{G}$ denotes the set of all possible gain patterns. Since each
entry is binary, $|\mathcal{G}|=2^T$. We then use a hurdle gate to predict the
categorical distribution $q_\phi(m_i \mid h(\mathbf{x}_i))$ over
$\mathcal{G}$.

Given $m_i$ and active coordinates $\mathcal{A}(m_i)=\{k \mid m_{i,k}=1\}$, we
form the standardized log-increment vector $z_i=[z_{i,1},\ldots,z_{i,T}]$. For
$k\in\mathcal{A}(m_i)$, we compute
\begin{equation}
\label{eq:standardize}
u_{i,k} = \log \Delta_{i,k}, \qquad z_{i,k} = (u_{i,k} - \mu_k)/\sigma_k,
\end{equation}
where $\mu_k$ and $\sigma_k$ are estimated from positive training increments at
position $k$; inactive coordinates ($k\notin\mathcal{A}(m_i)$) are zero-padded
($z_{i,k}=0$). Formally, the model defines a mixed discrete--continuous
generative process: the hurdle gate first draws a support pattern
$m_i \sim q_\phi(\cdot \mid h(\mathbf{x}_i))$, and the conditional diffusion
model then generates the active standardized log-increments
$z_{i,\mathcal{A}(m_i)} \sim p_\theta(\cdot \mid h(\mathbf{x}_i), m_i)$, while
inactive coordinates ($m_{i,k}=0$) carry point masses at zero (with
$m_i=\mathbf{0}$ directly yielding an all-zero trajectory). After generation, standardized increments are mapped back to raw increments and cumulatively summed to obtain the final LTV trajectory.

\textbf{Training.}
Training jointly optimizes the hurdle gate and the increment diffusion model.
For each target trajectory $\mathbf{y}_i$, we compute its increment vector $\Delta_i$, support
pattern $m_i$, and standardized increment vector $z_i$.
The hurdle gate is trained with a cross-entropy loss:
\begin{equation}
\label{eq:gate-loss}
\mathcal{L}_{\mathrm{gate}} = -\log q_\phi(m_i \mid h(\mathbf{x}_i)).
\end{equation}
For the continuous component, we train a masked diffusion model in the
standardized log-increment space. At diffusion timestep
$s\in\{1,\ldots,S\}$, where $S$ is the total number of diffusion steps,
Gaussian noise is added only to the active coordinates,
\begin{equation}
\label{eq:forward}
x_s = (\alpha_s z_i + \sigma_s \epsilon)\odot m_i, \quad
\epsilon\sim\mathcal{N}(0,I).
\end{equation}
Here, $x_s$ denotes the noisy increment vector at step $s$. The coefficients
$\alpha_s$ and $\sigma_s$ are determined by the predefined diffusion schedule.
The variable $\epsilon$ denotes standard Gaussian noise. Inactive coordinates
remain pinned to zero throughout the forward process.
The denoiser $D_\theta$ receives the noisy increments, the timestep, the
condition vector, and a learned gate-mask embedding $e_{m_i}$, and adopts the
$v$-prediction parameterization $v_s = \alpha_s \epsilon - \sigma_s z_i$. The diffusion loss is a masked mean squared error over active coordinates,
\begin{equation}
\label{eq:diff-loss}
\mathcal{L}_{\mathrm{diff}} =
\frac{\sum_{k=1}^{T} m_{i,k}\,
\left\| D_\theta(x_s,s,h(\mathbf{x}_i),e_{m_i})_k - v_{s,k}\right\|^2}
{\sum_{k=1}^{T} m_{i,k}},
\end{equation}
for $m_i \neq \mathbf{0}$, and $\mathcal{L}_{\mathrm{diff}} = 0$ for all-zero
trajectories ($m_i = \mathbf{0}$), which are supervised only by
$\mathcal{L}_{\mathrm{gate}}$. The overall objective is
$\mathcal{L} = \mathcal{L}_{\mathrm{gate}} + \mathcal{L}_{\mathrm{diff}}$. To improve the
robustness of the conditional denoiser, we further apply gate-mask conditioning
dropout: the true mask still determines the active coordinates, but its
embedding is occasionally replaced by a learned null embedding, leaving the
structural-zero mask unchanged.

\textbf{Inference.}
At the inference stage, \methodname produces a full predictive distribution over
multi-horizon cumulative LTV trajectories with a DDIM~\cite{song2021denoising}
reverse process. Given
$h(\mathbf{x}_i)$, the hurdle gate first yields
$q_\phi(m\mid h(\mathbf{x}_i))$. For each trajectory sample
$r \in \{1,\dots,N\}$, a mask $m^{(r)}$ is drawn from this distribution; if the
all-zero pattern is sampled, the model directly returns an all-zero trajectory.
Otherwise, the diffusion sampler generates the active standardized increments
$z_i^{(r)} \sim p_\theta(z \mid h(\mathbf{x}_i), m^{(r)})$, re-pinning inactive
coordinates to zero after each reverse step. The samples are decoded back to
raw increments,
\begin{equation}
\label{eq:decode}
\Delta_{i,k}^{(r)} = \exp\big(\mu_k + \sigma_k z_{i,k}^{(r)}\big)\, m_k^{(r)},
\end{equation}
and cumulatively summed into per-period samples
$\hat{y}_i^{(t_k,r)} = \sum_{\ell \le k} \Delta_{i,\ell}^{(r)}$, yielding $N$
trajectories $\{\widehat{\mathbf{y}}_i^{(r)}\}_{r=1}^{N}$ per user. To obtain a
single LTV estimate at each horizon, we average the $N$ sampled trajectories:
\begin{equation}
\label{eq:point}
\hat{y}_i^{(t_k)} = \frac{1}{N}\sum_{r=1}^{N}\hat{y}_i^{(t_k,r)}.
\end{equation}

 \section{Experiments}
\label{sec:experiment}
In this section, we evaluate \methodname through four main experiments,
including (1) an end-to-end evaluation of our method against state-of-the-art baselines on real-world datasets (\S~\ref{sec:end-to-end}),
(2) an effectiveness analysis of increment diffusion (\S~\ref{sec:eff-diffusion}),
(3) an ablation study to show the contribution of each module (\S~\ref{sec:ablation}),
and (4) sensitivity studies
(\S~\ref{sec:sensitivity}).

\subsection{Setup}
\label{sec:experiment-setup}

\textbf{Datasets}. We conduct experiments on two real-world datasets from a ride-hailing platform. 
The datasets cover two different cities, with 1 million users in each
city.\footnote{Data access was approved through the company's internal legal review
process. Before offline analysis, all data were anonymized and de-identified,
and no personally identifiable information was available to us. The data were
stored and processed only on secure, encrypted, and access-controlled internal
servers. They were destroyed after use in accordance with the approved
protocol.}
For each user, we extract privacy-preserving profile attributes and RFM 
features at multiple granularities. 
We also collect the user's 30 most recent order records to capture behavioral patterns. 
We consider four prediction horizons of 14, 30, 60, and 90 days.
Each dataset is randomly divided into training, validation, and test sets using an 8:1:1 ratio. 

\textbf{Baselines}. We compare \methodname{} with several LTV prediction methods. 
Since XGBoost~\cite{xgboost} does not natively support multi-horizon prediction, 
an independent model is trained for each prediction horizon. 
For machine-learning-based methods designed for single-horizon prediction, 
including ZILN~\cite{wang2019deepprobabilisticmodelcustomer}, ExpLTV~\cite{expltv}, and HiLTV~\cite{hiltv}, 
we add a multi-head output layer to enable joint multi-horizon prediction. 
For methods with native support for multi-horizon prediction, 
including ODMN~\cite{odmn}, GRePO-LTV~\cite{grepo}, and USE-LTV~\cite{useltv}, 
we adopt the architectures in their original papers.

\textbf{Metrics}. We use normalized root mean squared error (NRMSE), 
normalized mean absolute error (NMAE), 
and the area under the receiver operating characteristic curve (AUC) for evaluation. 
NRMSE and NMAE assess the accuracy of the predicted LTV values.
AUC evaluates how well predicted LTV distinguishes
paying users (LTV $>0$) from non-paying users (LTV $=0$).

\textbf{Hyperparameters}. For the inter-user module, we set the
candidate pool size to $200$ and retain $32$ final global users for each
target user. Since \methodname{} generates predictions through a stochastic denoising process, 
we set the number of DDIM denoising steps to 50. Following previous work~\cite{han2022card}, 
we draw 1{,}000 samples from the model output and use their mean as the final prediction. See Appendix B.2 for details of the network hyperparameters.

\begin{table*}[t]
\centering
\begingroup
\small
\setlength{\tabcolsep}{1pt}
\begin{tabular*}{\textwidth}{@{\extracolsep{\fill}}@{}ll*{12}{c}@{}}
\toprule
\textbf{Dataset} & \textbf{Method}
& \multicolumn{3}{c}{\textbf{14-Day LTV}}
& \multicolumn{3}{c}{\textbf{30-Day LTV}}
& \multicolumn{3}{c}{\textbf{60-Day LTV}}
& \multicolumn{3}{c}{\textbf{90-Day LTV}} \\
\cmidrule(lr){3-5}
\cmidrule(lr){6-8}
\cmidrule(lr){9-11}
\cmidrule(l){12-14}
& & NRMSE & NMAE & AUC
& NRMSE & NMAE & AUC
& NRMSE & NMAE & AUC
& NRMSE & NMAE & AUC \\
\midrule
Dataset A & XGBoost
& 1.3047 & 0.6591 & 0.8025
& 1.0696 & 0.5606 & 0.8141
& 0.9425 & 0.5056 & 0.8184
& 0.9179 & 0.4847 & 0.8177 \\
& ZILN
& 1.0931 & 0.6148 & 0.8144
& 0.9433 & 0.5262 & 0.8254
& 0.8492 & 0.4881 & \underline{0.8347}
& 0.8230 & 0.4698 & \underline{0.8361} \\
& ExpLTV
& 1.6710 & 0.6274 & 0.8019
& 0.9107 & 0.5237 & 0.8133
& 0.8273 & 0.4802 & 0.8170
& \underline{0.8043} & 0.4631 & 0.8160 \\
& ODMN
& 1.2648 & 0.6512 & 0.7996
& 1.0203 & 0.5448 & 0.8093
& 0.8869 & 0.4859 & 0.8130
& 0.8514 & 0.4643 & 0.8123 \\
& HiLTV
& 1.1148 & 0.5999 & 0.7970
& 0.9481 & 0.5079 & 0.8064
& 0.8477 & 0.4646 & 0.8075
& 0.8349 & 0.4493 & 0.8054 \\
& GRePO-LTV
& \underline{1.0675} & 0.6147 & \underline{0.8172}
& \underline{0.8988} & 0.5213 & \underline{0.8286}
& \underline{0.8095} & 0.4695 & 0.8327
& 0.8050 & 0.4616 & 0.8347 \\
& USE-LTV
& 1.1576 & \underline{0.5843} & 0.7639
& 0.9595 & \underline{0.5009} & 0.8195
& 0.8574 & \underline{0.4614} & 0.8250
& 0.8560 & \underline{0.4487} & 0.8180 \\
& \methodname{} (ours)
& \textbf{1.0582} & \textbf{0.5592} & \textbf{0.8207}
& \textbf{0.8862} & \textbf{0.4794} & \textbf{0.8314}
& \textbf{0.7993} & \textbf{0.4416} & \textbf{0.8410}
& \textbf{0.7922} & \textbf{0.4290} & \textbf{0.8415} \\
\midrule
Dataset B & XGBoost
& 1.4122 & 0.6792 & 0.8027
& 1.1333 & 0.5713 & 0.8152
& 0.9782 & 0.5054 & 0.8215
& 0.9349 & 0.4815 & 0.8228 \\
& ZILN
& \underline{1.1383} & 0.6289 & \underline{0.8174}
& 0.9553 & 0.5264 & \underline{0.8291}
& 0.8621 & 0.4764 & \underline{0.8409}
& 0.8317 & 0.4567 & \underline{0.8444} \\
& ExpLTV
& 1.2281 & 0.6259 & 0.8023
& \textbf{0.9063} & 0.5231 & 0.8139
& \textbf{0.8235} & 0.4782 & 0.8176
& \underline{0.8049} & 0.4620 & 0.8163 \\
& ODMN
& 1.3635 & 0.6547 & 0.7997
& 1.0847 & 0.5533 & 0.8102
& 0.9459 & 0.4943 & 0.8137
& 0.9064 & 0.4742 & 0.8148 \\
& HiLTV
& 1.1783 & 0.6201 & 0.8024
& 0.9887 & 0.5226 & 0.8142
& 0.8630 & 0.4618 & 0.8205
& 0.8437 & 0.4460 & 0.8220 \\
& GRePO-LTV
& 1.1805 & 0.6476 & 0.8094
& 0.9689 & 0.5399 & 0.8243
& 0.8660 & 0.4773 & 0.8312
& 0.8831 & 0.4839 & 0.8304 \\
& USE-LTV
& 1.2290 & \underline{0.6015} & 0.8136
& 1.0089 & \underline{0.5110} & 0.8259
& 0.8760 & \underline{0.4590} & 0.8333
& 0.8573 & \underline{0.4407} & 0.8330 \\
& \methodname{} (ours)
& \textbf{1.1272} & \textbf{0.5720} & \textbf{0.8210}
& \underline{0.9347} & \textbf{0.4902} & \textbf{0.8332}
& \underline{0.8285} & \textbf{0.4417} & \textbf{0.8447}
& \textbf{0.8037} & \textbf{0.4268} & \textbf{0.8477} \\
\bottomrule
\end{tabular*}
\endgroup
\caption{Overall performance comparison of \methodname against baseline methods
on two real-world datasets. The best results are highlighted in bold and the
second-best results are underlined. We evaluate NRMSE~($\downarrow$), NMAE~($\downarrow$),
and AUC~($\uparrow$) over four prediction horizons. \methodname achieves the best results in $22/24$ metric--horizon settings,
with average improvements of $3.3\%$--$16.5\%$ in NRMSE~($\downarrow$),
$4.1\%$--$13.5\%$ in NMAE~($\downarrow$), and
$0.6\%$--$3.2\%$ in AUC~($\uparrow$) over the baselines.}
\label{tab:results}
\end{table*}

\subsection{Overall Performance}
\label{sec:end-to-end}
In this subsection, we compare \methodname against all baselines to evaluate its
overall effectiveness on the two real-world datasets across all prediction
horizons. Table~\ref{tab:results} reports the overall comparison against all baselines.

First of all, \methodname{} achieves the strongest overall performance across datasets, 
prediction horizons, and evaluation metrics. It obtains the best results in 
nearly all evaluation settings and ranks second in the remaining cases, 
demonstrating the effectiveness of jointly modeling heterogeneous behavior and 
multi-horizon value increments.
USE-LTV and ODMN use MMoE-style architectures to capture heterogeneous
behavioral patterns. GRePO-LTV leverages inter-user signals through shared-POI
graphs, but the dense connectivity of ride-hailing users makes these
representations less informative than in its original sparse-graph setting. In
contrast, our heterogeneous context
encoder jointly models intra-user behavior and inter-user similarity, providing
a unified representation of heterogeneous user behavior in our setting.

\begin{figure}[t]
\centering
\includegraphics[width=0.9\linewidth]{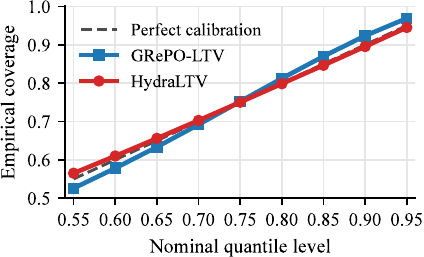}
\caption{Reliability curves of \methodname and GRePO-LTV on Dataset A.
The diagonal indicates perfect calibration.}
\label{fig:reliability}
\end{figure}

Beyond point-prediction accuracy, Figure~\ref{fig:reliability} evaluates the
calibration of the predictive distributions using reliability curves. For each
nominal level, empirical coverage is the horizon-averaged fraction of test users
whose realized LTV falls below the corresponding predicted quantile. We compare
\methodname{} with GRePO-LTV, the
only multi-horizon baseline that provides predictive quantiles.
The reliability
curve of \methodname{} remains closest to the diagonal, indicating that its
predictive distributions are well calibrated.

\begin{table}[t]
\centering
\begingroup
\small
\setlength{\tabcolsep}{3pt}
\begin{tabular}{@{}lccc@{}}
\toprule
\textbf{Model} & \textbf{Pearson} & \textbf{Spearman} & \textbf{Formal-tail} \\
\midrule
Factorized LogNormal          & 0.256 & 0.259 & 0.179 \\
Gaussian-Copula LogNormal     & 0.017 & \textbf{0.014} & 0.087 \\
Diffusion (ours)              & \textbf{0.008} & 0.018 & \textbf{0.034} \\
\bottomrule
\end{tabular}
\endgroup
\caption{Effectiveness of diffusion in conditional dependence recovery. All
methods share the same backbone and differ only in the conditional generation
head, so the comparison isolates the effect of the diffusion model. Pearson and
Spearman denote the off-diagonal RMSE between generated and observed residual
(rank-)correlation matrices; Formal-tail denotes the RMSE of directed
upper-tail conditional exceedance matrices. Lower is better. Details of the metrics can be found in Appendix B.3.}
\label{tab:dependence}
\end{table}

\subsection{Effectiveness of Diffusion}
\label{sec:eff-diffusion}
In this subsection, 
we illustrate the effectiveness of increment diffusion in recovering both the
within-user cross-horizon dependence of LTV trajectories and the per-horizon
value distributions.

\textbf{Cross-horizon dependence}. For a controlled comparison, we replace the diffusion head with either a
factorized log-normal head or a Gaussian-copula log-normal head, while keeping
the encoder and hurdle gate unchanged. This comparison addresses two questions:
(1) whether independently modeling value increments with log-normal
distributions is sufficient for multi-horizon prediction, and (2) whether
cross-horizon dependence can be adequately captured by a simple time-dependent
correlation function in a Gaussian copula. To isolate increment modeling from
zero-inflation modeling, we evaluate only users in Dataset A with positive value
increments at all prediction horizons.\footnote{Due to space limitations, the corresponding results for Dataset B are provided in Appendix C. These results yield conclusions consistent with those drawn in §4.3, §4.4, and §4.5.}

The results on conditional dependence recovery are reported in Table~\ref{tab:dependence}.
The factorized log-normal head fails to recover cross-horizon dependence
(Pearson RMSE $0.256$), showing that modeling per-horizon increments alone is
insufficient. The Gaussian-copula head recovers the linear and rank correlation
structure (Pearson $0.017$, Spearman $0.014$) but still misses the upper-tail
dependence (Formal-tail RMSE $0.087$), indicating that a simple time-related
correlation function cannot fully capture the dependence among horizons. The
diffusion head is comparable to the copula on Spearman RMSE while achieving the best
Pearson and Formal-tail results.

\textbf{Distributional Accuracy and Calibration}. 
Table~\ref{tab:calibration} reports the distributional performance on Dataset A.
The normalized continuous ranked
probability score (NCRPS) measures the discrepancy between the predictive
cumulative distribution and the observed outcome, with lower values indicating
greater distributional accuracy. The prediction interval coverage probability
(PICP) is the proportion of observations falling within a nominal prediction
interval, and values closer to the nominal coverage indicate better calibration.
The diffusion head achieves the lowest NCRPS and yields PICP values closest to
the nominal coverage levels for both the $80\%$ and $90\%$ prediction intervals,
indicating the best distributional accuracy and calibration.

\begin{table}[t]
\centering
\begingroup
\small
\setlength{\tabcolsep}{1.5pt}
\begin{tabular}{@{}lccc@{}}
\toprule
\textbf{Model} & \textbf{NCRPS} & \textbf{PICP@80\%} & \textbf{PICP@90\%} \\
\midrule
Factorized LogNormal      & 0.3467 & 84.1\% & 92.5\% \\
Gaussian-Copula LogNormal & 0.3468 & 85.1\% & 93.2\% \\
Diffusion (ours)          & \textbf{0.3456} & \textbf{83.2\%} & \textbf{91.8\%} \\
\bottomrule
\end{tabular}
\endgroup
\caption{Calibration of the predictive distributions on Dataset A, averaged
over all horizons. NCRPS: lower is better. PICP@$80\%$/$90\%$: closer to the
nominal level is better.}
\label{tab:calibration}
\end{table}

\subsection{Ablation Study}
\label{sec:ablation}
We conduct ablation studies on Dataset A to assess the contribution of each
component in \methodname{}. Since the heterogeneous context encoder contains
both intra-user and inter-user modules, we evaluate its representation design
through a nested ablation.
Further implementation details can be found in Appendix C.2. Table~\ref{tab:ablation} reports the results averaged across all prediction
horizons. \methodname{} achieves the best overall performance. Removing the inter-user
module increases NRMSE, while removing the entire heterogeneous encoder
increases it further, confirming the benefits of intra-user modeling and
similar-user information. Replacing the increment diffusion head causes the
largest NMAE increase, highlighting its role in reducing absolute prediction
errors. Overall, the encoder and diffusion head provide complementary gains.

\begin{table}[t]
\centering
\begingroup
\small
\setlength{\tabcolsep}{2.5pt}
\begin{tabular}{@{}lccc@{}}
\toprule
\textbf{Method} & \textbf{NRMSE} & \textbf{NMAE} & \textbf{AUC} \\
\midrule
\methodname w/o inter-user module     & 0.8880 & 0.4798 & \textbf{0.8346} \\
\methodname w/o heterogeneous encoder & 0.8902 & 0.4803 & 0.8335 \\
\midrule
\methodname w/o increment diffusion   & 0.8877 & 0.5094 & 0.8342 \\
\midrule
\methodname                           & \textbf{0.8840} & \textbf{0.4773} & 0.8336 \\
\bottomrule
\end{tabular}
\endgroup
\caption{Ablation study of \methodname.}
\label{tab:ablation}
\end{table}

\subsection{Sensitivity Study}
\label{sec:sensitivity}

\begin{figure}[t]
\centering
\begin{subfigure}[b]{0.48\linewidth}
    \centering
    \includegraphics[width=\linewidth]{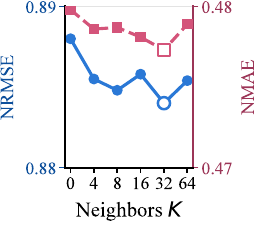}
    \caption{Number of neighbors.}
    \label{fig:sens-neighbors}
\end{subfigure}
\hfill
\begin{subfigure}[b]{0.48\linewidth}
    \centering
    \includegraphics[width=\linewidth]{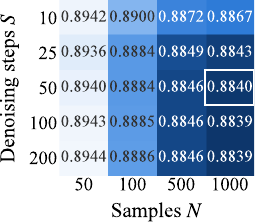}
    \caption{Horizon-averaged NRMSE.}
    \label{fig:sens-nrmse}
\end{subfigure}
\caption{Sensitivity of \methodname on Dataset A. (a) Horizon-averaged NMAE
and NRMSE over the number of retrieved neighbors; $K=32$ is the default setting.
(b) Horizon-averaged NRMSE over the diffusion inference grid; the outlined cell
marks our default
($S=50$, $N=1{,}000$).}
\label{fig:sensitivity}
\end{figure}

We analyze the sensitivity of \methodname on Dataset A to the number of
retrieved neighbors $K$, DDIM denoising steps, and inference samples.
Figure~\ref{fig:sens-neighbors} shows that all settings with inter-user
neighbors ($K>0$) outperform $K=0$, with only minor variations in NRMSE and
NMAE.
Figure~\ref{fig:sens-nrmse} reports horizon-averaged NRMSE over the diffusion
parameter grid. NRMSE saturates beyond $N=500$ and remains stable for
$S\geq25$, indicating robustness to the inference configuration.

 \section{Conclusion}
\label{sec:conclusion}

In this paper, we study multi-horizon customer lifetime value prediction on
ride-hailing platforms, focusing on two key challenges: capturing heterogeneous
user behavior and jointly characterizing LTV trajectories across multiple
horizons. We propose \methodname{}, a framework
that combines a heterogeneous context encoder with a hurdle-gated increment
diffusion head. The encoder integrates intra-user behavior with inter-user similarities to learn user
representations. The diffusion head decomposes cumulative LTV into non-negative
value increments and models their joint distribution, thereby producing
monotonic predictions while capturing variations and dependencies across
horizons.
\section*{Acknowledgments}
This work is supported by National Natural Science Foundation of China
(Project 62502412), Guangdong Province (Project 2024QN11X097),
Guangdong Basic and Applied Basic Research Foundation
(Project 2025A1515140095),
HKUST-HKUST(GZ) Cross-campus Collaborative Research Scheme
under the ``1+1+1'' Joint Funding Program (G\_2025\_081),
Research Funds CCF-GAIA202623,
and Science and Technology Development Fund of the Macau S.A.R.
and the Open Research Project of State Key Laboratory of
Internet of Things for Smart City (University of Macau)
(No. IOTSC/ORP04/2027).
\bibliography{adaptltv}

\clearpage
\appendix
\input{supplementary}

\end{document}

%% file: supplementary.tex
\section{Details of HydraLTV Algorithm}

In this section, we provide detailed pseudocode for the end-to-end
\methodname pipeline, complementing the algorithmic description in
Section~\ref{sec:method} of the main paper. We first  present the complete training procedure for jointly optimizing the
heterogeneous context encoder and the hurdle-gated increment diffusion head,
and then describe the offline user analysis used
to construct heterogeneous behavioral contexts and retrieve comparable users.

\subsection{Training}

In this subsection, we present the end-to-end training procedure for \methodname, as summarized in Algorithm~\ref{alg:hydra-training}.

 \begin{algorithm}[H]
  \caption{End-to-End Training of \methodname}
  \label{alg:hydra-training}
  \begin{algorithmic}[1]
  \STATE \textbf{Input:} user profiles and recent trip sequences $\mathcal D$;
  training-user set $\mathcal V_{\mathrm{tr}}$; target LTV trajectories
  $\mathbf y_i$
  \STATE \textbf{Parameters:} heterogeneous context encoder, hurdle gate
  $q_\phi$, denoiser $D_\theta$, and diffusion coefficients
  $\{(\alpha_s,\sigma_s)\}_{s=1}^{S}$
  \STATE \textbf{Output:} trained \methodname model
  \STATE Construct and cache $\{\mathcal H_i^{\mathrm{ctx}}\}$ and
  $\mathcal H^{\mathrm{usr}}$ using Algorithm~\ref{alg:offline-analysis}
  \STATE Compute $\Delta_i$ and $m_i$ from $\mathbf y_i$; estimate
  $\mu_k,\sigma_k$ from positive training increments
  \FOR{each training epoch}
    \FOR{each mini-batch of training users}
      \STATE Apply stacked intra-user propagation and layerwise inter-user
      refinement using $\mathcal H_i^{\mathrm{ctx}}$ and
      $\mathcal H^{\mathrm{usr}}$
      \STATE Encode the recent trip sequence with the GRU and fuse all context
      representations to obtain $h(\mathbf x_i)$
      \STATE Standardize the active increments as $z_i$ and pin inactive
      coordinates to zero according to $m_i$
      \STATE Sample $s$ and $\epsilon$, and construct
      $x_s=(\alpha_s z_i+\sigma_s\epsilon)\odot m_i$
      \STATE Apply gate-mask conditioning dropout to $e_{m_i}$
      \STATE Evaluate $q_\phi(m_i\mid h(\mathbf x_i))$ and
      $D_\theta(x_s,s,h(\mathbf x_i),e_{m_i})$
      \STATE Set $\mathcal L=\mathcal L_{\mathrm{gate}}+
      \mathcal L_{\mathrm{diff}}$ (with $\mathcal L_{\mathrm{diff}}=0$ if
      $m_i=\mathbf{0}$) and jointly update the encoder, gate, and denoiser
    \ENDFOR
  \ENDFOR
  \STATE \textbf{return} the trained \methodname model
  \end{algorithmic}
  \end{algorithm}

\subsection{Offline Analysis}
\label{sec:supp-offline-analysis}

The offline stage converts each user's recent trip sequence into two graph
artifacts.  The first is a user-centered heterogeneous context graph containing
POI, temporal, and spatial nodes.  The second is a conditional user--user graph
that connects every target user only to comparable training users.  Both
artifacts are constructed once and cached before model training.

\textbf{Heterogeneous behavioral contexts.}
For each trip, we map its origin and destination to POI tokens, its call time to
a weekday--time-segment token, and its  spatial behavior to a
quantile-based spatial bucket.  Repeated occurrences of a context $c$ of type
$m\in\{\mathrm{poi},\mathrm{temp},\mathrm{spatial}\}$ are merged into one
user--context edge with attributes
\begin{equation}
\mathbf e_{ic}^{m}=
\left[
 \log(1+n_{ic}^{m}),\ 
 \log(1+a_{ic}^{m}),\ 
 \log(1+a_{ic}^{m}/n_{ic}^{m}),\ 
 \rho_{ic}^{m}
\right],
\label{eq:supp-local-edge}
\end{equation}
where $n_{ic}^{m}$ and $a_{ic}^{m}$ are the occurrence count and total historical
value, respectively,  and $\rho_{ic}^{m}\in[0,1]$ measures how long before
  the prediction date user $i$ most recently exhibited context $c$, scaled over
  the historical observation window. A smaller $\rho_{ic}^{m}$ therefore indicates
  more recent activity.  These edges define the three typed neighborhoods used by the
intra-user encoder.

\textbf{Conditional comparable-user retrieval.}
Let $\mathbf r_i$ be user $i$'s   RFM 
vector and $\bar{\mathbf r}_i=\mathbf r_i/\|\mathbf r_i\|_2$.  We first form a
candidate set $\mathcal C_i$ containing the $J$ training users with the largest
RFM cosine similarity
$s_{iv}^{\mathrm{rfm}}=\bar{\mathbf r}_i^{\top}\bar{\mathbf r}_v$ where user $i$
itself is excluded.  Restricting the
next stage to $\mathcal C_i$ avoids comparing users with incompatible LTV scales.

We then characterize behavior under the seven context keys
\begin{equation}
\begin{split}
\mathcal P=\{&\mathrm{poi},\mathrm{temp},\mathrm{spatial},(\mathrm{poi},\mathrm{temp}),(\mathrm{poi},\mathrm{spatial}),\\&(\mathrm{temp},\mathrm{spatial}),(\mathrm{poi},\mathrm{temp},\mathrm{spatial})\},
\end{split}
\label{eq:supp-meta-paths}
\end{equation}
corresponding to the seven user--context--user meta-paths in the main paper.
For a context key $c$ on path $p \in \mathcal P$ (e.g., a POI--time pair for $p=(\mathrm{poi},\mathrm{temp})$), define the count share $f_{ic}^{p}$, value
share $m_{ic}^{p}$, and window-normalized recency lag $\rho_{ic}^{p}$.  Its
normalized importance to user $i$ is
\begin{equation}
\begin{split}
\widetilde w_{ic}^{p}
 &=0.5 f_{ic}^{p}+0.3m_{ic}^{p}
   +0.2f_{ic}^{p}\exp(-\rho_{ic}^{p}),\\
w_{ic}^{p}
 &=\widetilde w_{ic}^{p}\Big/\sum_{c'}\widetilde w_{ic'}^{p}.
\end{split}
\label{eq:supp-context-weight}
\end{equation}
For target user $i$, let $v\in\mathcal C_i\subseteq
\mathcal V_{\mathrm{tr}}$ denote a candidate training user, where
$\mathcal V_{\mathrm{tr}}$ is the set of eligible training neighbors. For path $p$, $\mathcal Q_i^{p}$ contains the $C$ keys with the largest
$w_{ic}^{p}$, and for each key $c\in\mathcal Q_i^{p}$,
$\mathcal B_{i,c}^{p}\subseteq\mathcal C_i$ retains at most the $B$ candidates
in $\mathcal C_i$ with the largest positive $w_{vc}^{p}$ (all matching
candidates if fewer than $B$ occur). The meta-path score between $i$ and $v$ is
\begin{equation}
\begin{split}
\widetilde s_{iv}^{p}
&=\sum_{c\in\mathcal Q_i^{p}}
\mathbf{1}\!\left[v\in\mathcal B_{i,c}^{p}\right]
w_{ic}^{p}
\frac{w_{vc}^{p}}
     {\sum_{u\in\mathcal V_{\mathrm{tr}}}w_{uc}^{p}},\\
s_{iv}^{p}
&=\frac{\widetilde s_{iv}^{p}}
       {\sum_{v'\in\mathcal C_i}\widetilde s_{iv'}^{p}},
\end{split}
\label{eq:supp-path-score}
\end{equation}
Here, $w_{ic}^{p}$ emphasizes context importance, while the
population-normalized $w_{vc}^{p}$ measures how strongly candidate $v$
exhibits each context and downweights ubiquitous contexts. The normalization
over $\mathcal C_i$ makes the seven $s_{iv}^{p}$ comparable (with $s_{iv}^{p}=0$
if $\sum_{v'\in\mathcal C_i}\widetilde s_{iv'}^{p}=0$).

Finally, candidates are reranked by
\begin{equation}
q_{iv}=s_{iv}^{\mathrm{rfm}}
      +\frac{\lambda}{7}\sum_{p\in\mathcal P}s_{iv}^{p}.
\label{eq:supp-rerank}
\end{equation}
The top $K$ candidates form $\mathcal N(i)$.  Importantly, $q_{iv}$ is used
only for neighbor selection.  The graph stores the full eight-dimensional edge
evidence $\mathbf e_{iv}=[s_{iv}^{\mathrm{rfm}},
(s_{iv}^{p})_{p\in\mathcal P}]$, allowing the learned edge-aware attention in
Section~\ref{subsec:heterogeneous_encoder} to decide how much each type of similarity should contribute.  We
use $J=200$, $K=32$, $\lambda=0.5$, $B=128$, and $C=8$.

 \begin{algorithm}[H]
  \caption{Offline User Analysis}
  \label{alg:offline-analysis}
  \begin{algorithmic}[1]
  \STATE \textbf{Input:} user profiles and recent trip sequences $\mathcal D$;
  training-user set $\mathcal V_{\mathrm{tr}}$
  \STATE \textbf{Parameters:} $J,K,\lambda,B,C$
  \STATE \textbf{Output:} local context graphs
  $\{\mathcal H_i^{\mathrm{ctx}}\}$ and conditional user graph
  $\mathcal H^{\mathrm{usr}}$
  \STATE Build POI, weekday--time, and spatial-bucket vocabularies

  \FOR{each user $i$}
      \STATE Map contexts to types  $\{\mathrm{poi},\mathrm{temp},\mathrm{spatial}\}$
      \STATE For each type $m\in\{\mathrm{poi},\mathrm{temp},\mathrm{spatial}\}$
      and each observed context $c$ of that type, aggregate its occurrences
      and compute $\mathbf e_{ic}^{m}$ by Eq.~\eqref{eq:supp-local-edge}
      \STATE Construct $\mathcal H_i^{\mathrm{ctx}}$ from the typed edges
      $\{(i,c,m,\mathbf e_{ic}^{m})\}$
      \FOR{each path $p\in\mathcal P$}
          \STATE Form context keys and compute $w_{ic}^{p}$ by
          Eq.~\eqref{eq:supp-context-weight}
      \ENDFOR
  \ENDFOR

  \FOR{each target user $i$}
\STATE Set $\mathcal C_i$ to the $J$ training users in
      $\mathcal V_{\mathrm{tr}}\setminus\{i\}$ with the
      largest $s_{iv}^{\mathrm{rfm}}$
      \FOR{each path $p\in\mathcal P$}
          \STATE Let $\mathcal Q_i^{p}$ contain the top $C$ keys by
          $w_{ic}^{p}$
          \STATE For each key $c\in\mathcal Q_i^{p}$, let
          $\mathcal B_{i,c}^{p}\subseteq\mathcal C_i$ contain at most the $B$
          candidates in $\mathcal C_i$ with the largest positive $w_{vc}^{p}$
          \STATE Compute $\{s_{iv}^{p}:v\in\mathcal C_i\}$ by
          Eq.~\eqref{eq:supp-path-score}
      \ENDFOR
      \STATE Set
      $\mathcal N(i)\leftarrow
      \operatorname{TopK}_{v\in\mathcal C_i}q_{iv}$
      using Eq.~\eqref{eq:supp-rerank}
      \STATE Add $(i,v,\mathbf e_{iv})$ to $\mathcal H^{\mathrm{usr}}$
      for every $v\in\mathcal N(i)$
  \ENDFOR

  \STATE Cache and \textbf{return}
  $\{\mathcal H_i^{\mathrm{ctx}}\},\mathcal H^{\mathrm{usr}}$
  \end{algorithmic}
  \end{algorithm}

\section{Experiment Settings}

\subsection{Experimental Environment}

All experiments were conducted on a server equipped with an NVIDIA RTX A6000
GPU and an 8-core CPU. The software environment used
Python 3.12 and PyTorch 2.5.

\subsection{Other hyperparameters}

\textbf{Training configuration.} The model was trained for up to 40 epochs
with a batch size of 512 using AdamW. The initial learning rate and weight
decay were set to $10^{-3}$ and $10^{-4}$, respectively. We used a linear
warm-up over the first 500 optimization steps, followed by cosine annealing.
Gradients were clipped to a maximum norm of 1.0.

\textbf{Network hyperparameters.} All categorical features were mapped to
16-dimensional embeddings, while the POI, temporal, and spatial context
embeddings were set to 32 dimensions. We used a shared hidden dimension of 64
throughout the heterogeneous encoder. The heterogeneous context encoder
contained 2 edge-gated message-passing layers with 4 attention heads, and the
recent trip sequence was encoded by a single-layer GRU with a hidden dimension of
64. The resulting representations were projected through an MLP with hidden
dimensions of 512 and 256 to produce a 256-dimensional conditioning vector. A
dropout rate of 0.1 was applied throughout the backbone. The diffusion denoiser
used two hidden layers of dimensions 256 and 128, together with a
128-dimensional diffusion-timestep embedding and a 32-dimensional gate-mask
embedding.

\subsection{Experiment Metrics}
\label{sec:supp-experiment-metrics}

In this subsection, we describe the computation of the three
dependence-recovery metrics reported in Table~\ref{tab:dependence} of the main paper: Pearson
RMSE, Spearman RMSE, and Formal-tail RMSE. All three metrics are computed on
the test users whose
value increments are positive in all four prediction intervals. Following the
notation in the main paper, this full-increment cohort is
$\mathcal{I}_{\mathrm{fi}}=\{i:m_i=(1,\ldots,1)\}$ (the \texttt{1111}
cohort), where $T=4$ and $n=|\mathcal{I}_{\mathrm{fi}}|$. We index each
conditional generation head by $b$. For every head $b$ and user $i$, we force
the true full-increment mask and draw $N$ standardized log-increment samples
$\{z_i^{(b,r)}\}_{r=1}^{N}$. This isolates cross-horizon increment
dependence from hurdle-gate errors.

To construct a single observed dependence target for all heads, we use the
diffusion head as a fixed conditional-mean reference. Specifically, let
\begin{equation}
    \widehat{\eta}_{i,k}
    =\frac{1}{N}\sum_{r=1}^{N}z_{i,k}^{(\mathrm{diff},r)},
    \qquad
    \widetilde{z}_{i,k}=z_{i,k}-\widehat{\eta}_{i,k},
\end{equation}
where $z_{i,k}$ is the observed standardized log-increment defined in the main
paper and $\widetilde{z}_{i,k}$ is its conditional residual. Let
$\widetilde{z}_i=[\widetilde{z}_{i,1},\ldots,\widetilde{z}_{i,T}]$. Using the
same $\widehat{\eta}_{i,k}$ for every head ensures that all three heads are
compared against the same observed target.

\textbf{Pearson RMSE.}
The observed Pearson target is
$\mathbf{R}_{\mathrm{obs}}^{P}
=\operatorname{Corr}_{i\in\mathcal{I}_{\mathrm{fi}}}
(\widetilde{z}_{i})$.
For head $b$, we first calculate the within-user sample covariance from its
$N$ conditional trajectories and then average these covariance matrices over
users:
\begin{equation}
    \overline{\mathbf{\Sigma}}_{b}^{P}
    =\frac{1}{n}\sum_{i\in\mathcal{I}_{\mathrm{fi}}}
      \operatorname{Cov}_{r=1}^{N}
      \!\left(z_{i}^{(b,r)}\right).
\end{equation}
Let
$\mathbf{D}_{b}^{P}
=\operatorname{diag}(\overline{\Sigma}_{b,11}^{P},\ldots,
\overline{\Sigma}_{b,TT}^{P})$.
The corresponding generated correlation matrix is
\begin{equation}
    \mathbf{R}_{b}^{P}
    =(\mathbf{D}_{b}^{P})^{-1/2}
      \overline{\mathbf{\Sigma}}_{b}^{P}
      (\mathbf{D}_{b}^{P})^{-1/2}.
\end{equation}
This within-user centering prevents variation in users' conditional means from
being counted as generated cross-horizon dependence. With
$\mathcal{O}=\{(j,k)\in\{1,\ldots,T\}^{2}:j\ne k\}$, the reported value is
\begin{equation}
    \operatorname{RMSE}_{P}(b)
    =
    \left[
    \frac{1}{|\mathcal{O}|}
    \sum_{(j,k)\in\mathcal{O}}
    \left(R_{b,jk}^{P}-R_{\mathrm{obs},jk}^{P}\right)^{2}
    \right]^{1/2}.
\end{equation}

\textbf{Spearman RMSE.}
For each interval $k$, observed residuals are ranked across the $n$ users,
whereas generated values are ranked across the $N$ conditional samples within
each user. Define the scaled ranks
\begin{equation}
    U_{i,k}^{\mathrm{obs}}
    =\frac{\operatorname{rank}_{i}
      (\widetilde{z}_{\cdot,k})}{n+1},
    \qquad
    U_{i,k}^{(b,r)}
    =\frac{\operatorname{rank}_{r}
      (z_{i,k}^{(b,\cdot)})}{N+1}.
\end{equation}
Using the vectors $\mathbf{U}_{i}^{\mathrm{obs}}$ and
$\mathbf{U}_{i}^{(b,r)}$, respectively, we form
\begin{equation}
\begin{aligned}
    \mathbf{R}_{\mathrm{obs}}^{S}
    &=\operatorname{Corr}_{i\in\mathcal{I}_{\mathrm{fi}}}
      (\mathbf{U}_{i}^{\mathrm{obs}}),\\
    \overline{\mathbf{\Sigma}}_{b}^{S}
    &=\frac{1}{n}\sum_{i\in\mathcal{I}_{\mathrm{fi}}}
      \operatorname{Cov}_{r=1}^{N}
      \!\left(\mathbf{U}_{i}^{(b,r)}\right).
\end{aligned}
\end{equation}
The covariance matrix is converted to a correlation matrix by
\begin{equation}
\begin{aligned}
    \mathbf{D}_{b}^{S}
    &=\operatorname{diag}(\overline{\Sigma}_{b,11}^{S},\ldots,
      \overline{\Sigma}_{b,TT}^{S}),\\
    \mathbf{R}_{b}^{S}
    &=(\mathbf{D}_{b}^{S})^{-1/2}
      \overline{\mathbf{\Sigma}}_{b}^{S}
      (\mathbf{D}_{b}^{S})^{-1/2}.
\end{aligned}
\end{equation}
The Spearman recovery error is
\begin{equation}
    \operatorname{RMSE}_{S}(b)
    =
    \left[
    \frac{1}{|\mathcal{O}|}
    \sum_{(j,k)\in\mathcal{O}}
    \left(R_{b,jk}^{S}-R_{\mathrm{obs},jk}^{S}\right)^{2}
    \right]^{1/2}.
\end{equation}

\textbf{Formal-tail RMSE.}
At tail level $q$, the empirical directed conditional exceedance from interval
$j$ to interval $k$ in the observed residuals is
\begin{equation}
    C_{\mathrm{obs},jk}(q)
    =
    \frac{\sum_{i\in\mathcal{I}_{\mathrm{fi}}}
          \mathbf{1}[U_{i,j}^{\mathrm{obs}}>q,
                      U_{i,k}^{\mathrm{obs}}>q]}
         {\sum_{i\in\mathcal{I}_{\mathrm{fi}}}
          \mathbf{1}[U_{i,j}^{\mathrm{obs}}>q]}.
\end{equation}
The corresponding generated quantity for head $b$ aggregates exceedances over
users and conditional samples before taking the ratio:
\begin{equation}
    C_{b,jk}(q)
    =
    \frac{\sum_{i\in\mathcal{I}_{\mathrm{fi}}}\sum_{r=1}^{N}
          \mathbf{1}[U_{i,j}^{(b,r)}>q,
                      U_{i,k}^{(b,r)}>q]}
         {\sum_{i\in\mathcal{I}_{\mathrm{fi}}}\sum_{r=1}^{N}
          \mathbf{1}[U_{i,j}^{(b,r)}>q]}.
\end{equation}
We use the pre-specified tail levels
$\mathcal{Q}=\{0.90,0.95\}$ for the \texttt{1111} cohort, corresponding to the
upper $10\%$ and upper $5\%$ residual regions. The ordered interval pairs are
directed and are not symmetrized. For each $q$, let
$\mathcal{O}_{q}\subseteq\mathcal{O}$ contain the pairs with at least ten
observed joint exceedances.
Let
\begin{equation}
    E_{b,jk}(q)=C_{b,jk}(q)-C_{\mathrm{obs},jk}(q).
\end{equation}
The reported Formal-tail RMSE is
\begin{equation}
    \operatorname{RMSE}_{\mathrm{tail}}(b)
    =
    \left[
    \frac{
      \sum_{q\in\mathcal{Q}}\sum_{(j,k)\in\mathcal{O}_{q}}
      E_{b,jk}^{2}(q)
    }{
      \sum_{q\in\mathcal{Q}}|\mathcal{O}_{q}|
    }
    \right]^{1/2}.
\end{equation}
For reference, the population conditional exceedance probability equals
$1-q$ under independence. Using ranks makes the tail metric invariant to
monotone marginal transformations and keeps the evaluation focused on
cross-horizon dependence. Lower values are better for all three RMSEs.

\textbf{Normalized Energy Score ($\mathrm{nES}$ and $\mathrm{nES}_{\Delta}$).}
To evaluate full multivariate trajectory-level distributional fidelity across
all horizons simultaneously, we adopt the normalized energy score
($\mathrm{nES}$). For user $i$ with observed cumulative LTV trajectory
$\mathbf{y}_i$ and $N$ generated trajectories
$\{\widehat{\mathbf{y}}_i^{(r)}\}_{r=1}^{N}$, the empirical energy score is
\begin{equation}
\begin{aligned}
    \operatorname{ES}_i
    &= \frac{1}{N}\sum_{r=1}^{N}\left\|\widehat{\mathbf{y}}_i^{(r)} - \mathbf{y}_i\right\|_2 \\
    &\quad - \frac{1}{2N^{2}}\sum_{r=1}^{N}\sum_{r'=1}^{N}
      \left\|\widehat{\mathbf{y}}_i^{(r)} - \widehat{\mathbf{y}}_i^{(r')}\right\|_2.
\end{aligned}
\label{eq:supp-es}
\end{equation}
Averaging over the evaluation cohort $\mathcal{I}_{\mathrm{fi}}$ and normalizing by the
mean observed trajectory norm gives
\begin{equation}
    \mathrm{nES}
    = \frac{\sum_{i\in\mathcal{I}_{\mathrm{fi}}}\operatorname{ES}_i}
           {\sum_{i\in\mathcal{I}_{\mathrm{fi}}}\left\|\mathbf{y}_i\right\|_2}.
    \label{eq:supp-nes}
\end{equation}
Analogously, the increment-space normalized energy score
($\mathrm{nES}_{\Delta}$) applies Eqs.~\eqref{eq:supp-es}--\eqref{eq:supp-nes}
directly to the interval increment vectors $\Delta_i$ and generated increment
samples $\{\Delta_i^{(r)}\}_{r=1}^{N}$. Lower values of $\mathrm{nES}$ and
$\mathrm{nES}_{\Delta}$ indicate better multivariate distributional fit.

\section{Extended Experiment Results}

\subsection{Effectiveness of Diffusion on Dataset B}

To complement the conditional dependence results on Dataset A reported in
Table~\ref{tab:dependence} of the main paper, we evaluate the same three conditional generation
heads on Dataset B. Table~\ref{tab:dependence-dataset-b} reports their Pearson,
Spearman, and Formal-tail RMSEs.

\begin{table}[H]
\centering
\begingroup
\small
\setlength{\tabcolsep}{2.5pt}
\resizebox{\columnwidth}{!}{%
\begin{tabular}{@{}lccc@{}}
\toprule
\textbf{Model} & \textbf{Pearson} & \textbf{Spearman} & \textbf{Formal-tail} \\
\midrule
Factorized LogNormal              & 0.254 & 0.258 & 0.174 \\
Gaussian-Copula LogNormal         & 0.011 & 0.014 & 0.082 \\
Diffusion (ours)                  & \textbf{0.010} & \textbf{0.010} & \textbf{0.034} \\
\bottomrule
\end{tabular}
}
\endgroup
\caption{Effectiveness of diffusion in conditional dependence recovery on
Dataset B. All reported values are RMSEs, and lower values are better.}
\label{tab:dependence-dataset-b}
\end{table}

The diffusion head achieves the lowest error on all three metrics. The
improvements are especially clear for Spearman and Formal-tail RMSE, confirming
its ability to recover nonlinear and upper-tail cross-horizon dependencies.

Table~\ref{tab:calibration-dataset-b} further compares the distributional
accuracy and calibration of the three conditional generation heads on Dataset
B, averaged across all prediction horizons. The diffusion head obtains the lowest average NCRPS and yields the average PICP
values closest to the nominal coverage levels, demonstrating strong
distributional accuracy and calibration on Dataset B.

\begin{table}[H]
\centering
\begingroup
\small
\setlength{\tabcolsep}{1.5pt}
\begin{tabular}{@{}lccc@{}}
\toprule
\textbf{Model} & \textbf{NCRPS} & \textbf{PICP@80\%}
& \textbf{PICP@90\%} \\
\midrule
Factorized LogNormal      & 0.3510 & 84.2\% & 92.5\% \\
Gaussian-Copula LogNormal & 0.3517 & 85.6\% & 93.5\% \\
Diffusion (ours)          & \textbf{0.3502} & \textbf{83.8\%} & \textbf{92.2\%} \\
\bottomrule
\end{tabular}
\endgroup
\caption{Distributional accuracy and calibration on Dataset B, averaged over
all prediction horizons. Lower NCRPS is better, while PICP values closer to
the nominal coverage levels are better. The best results are highlighted in
bold.}
\label{tab:calibration-dataset-b}
\end{table}

\textbf{Comparison with a flexible mixture-density head.}
To further evaluate the benefit of nonparametric diffusion over a flexible
parametric density estimator in the 4-horizon increment space, we replace the
diffusion head with a Mixture Density Network (MDN) head while keeping the
heterogeneous context encoder and hurdle gate fixed. As shown in
Table~\ref{tab:mdn-comparison}, unlike MDN's predefined mixture family, the
diffusion head achieves better overall multivariate distributional fit
($\mathrm{nES}$ and $\mathrm{nES}_{\Delta}$) and substantially stronger
upper-tail dependence recovery (Formal-tail RMSE $0.034$ vs.\ $0.059$).

\begin{table}[H]
\centering
\begingroup
\footnotesize
\setlength{\tabcolsep}{1.8pt}
\begin{tabular}{@{}lccccc@{}}
\toprule
\textbf{Head} & \textbf{nES} & \textbf{nES}$_{\mathbf{\Delta}}$ & \textbf{Pearson} & \textbf{Spearman} & \textbf{Formal-tail} \\
\midrule
MDN              & 0.359 & 0.462 & 0.015 & \textbf{0.007} & 0.059 \\
Diffusion (ours) & \textbf{0.347} & \textbf{0.452} & \textbf{0.010} & 0.010 & \textbf{0.034} \\
\bottomrule
\end{tabular}
\endgroup
\caption{Comparison between a Mixture Density Network (MDN) head and our
diffusion head on Dataset B (lower is better for all metrics).}
\label{tab:mdn-comparison}
\end{table}

\textbf{Trajectory generation across user volatility levels.}
To assess distributional generation quality across heterogeneous user groups,
we partition users into low-, mid-, and high-volatility terciles according to
the across-horizon coefficient of variation (CV) of their LTV increments and
evaluate the trajectory-level $\mathrm{nES}$. As reported in
Table~\ref{tab:volatility-nes}, the diffusion head consistently achieves the
lowest $\mathrm{nES}$ across all volatility regimes, with the largest gains on
mid- and high-volatility users.

\begin{table}[H]
\centering
\begingroup
\small
\setlength{\tabcolsep}{3pt}
\begin{tabular}{@{}lccc@{}}
\toprule
\textbf{Head} & \textbf{Low} & \textbf{Mid} & \textbf{High} \\
\midrule
Factorized LogNormal      & 0.279 & 0.358 & 0.450 \\
Gaussian-Copula LogNormal & 0.281 & 0.355 & 0.440 \\
Diffusion (ours)          & \textbf{0.276} & \textbf{0.340} & \textbf{0.425} \\
\bottomrule
\end{tabular}
\endgroup
\caption{Trajectory-level normalized energy score ($\mathrm{nES}$, lower is
better) on Dataset B across user volatility terciles grouped by across-horizon
increment CV.}
\label{tab:volatility-nes}
\end{table}

\subsection{Ablation Study on Dataset B}

\textbf{Implementation details}. The \emph{\methodname{} w/o inter-user module} variant removes
the aggregation of retrieved similar users and retains only the user's own
behavioral information. The \emph{\methodname{} w/o heterogeneous encoder}
variant replaces the original encoder with an MLP for static features and a GRU
for sequential features.
We separately evaluate \emph{\methodname{} w/o increment diffusion}, which
replaces the increment diffusion head with a multi-task ZILN output head.

To complement the ablation results on Dataset A reported in Table~\ref{tab:ablation} of the
main paper, we report the corresponding results on Dataset B in Table~\ref{tab:ablation-dataset-b}. All
results are averaged across the four prediction horizons.

\begin{table}[H]
\centering
\begingroup
\small
\setlength{\tabcolsep}{2.5pt}
\begin{tabular}{@{}lccc@{}}
\toprule
\textbf{Method} & \textbf{NRMSE} & \textbf{NMAE} & \textbf{AUC} \\
\midrule
\methodname w/o inter-user module     & 0.9256 & 0.4845 & 0.8373 \\
\methodname w/o heterogeneous encoder & 0.9306 & 0.4851 & 0.8375 \\
\midrule
\methodname w/o increment diffusion   & 0.9325 & 0.5222 & \textbf{0.8377} \\
\midrule
\methodname                           & \textbf{0.9235} & \textbf{0.4827} & 0.8367 \\
\bottomrule
\end{tabular}
\endgroup
\caption{Ablation study of \methodname on Dataset B.}
\label{tab:ablation-dataset-b}
\end{table}

Table~\ref{tab:ablation-dataset-b} shows that removing either the inter-user
module or the entire heterogeneous context encoder degrades performance on
Dataset B, consistent with the results on Dataset A.

\subsection{Full Sensitivity Studies}

\begin{figure}[H]
\centering
\begin{subfigure}[b]{0.48\columnwidth}
    \centering
    \includegraphics[width=\linewidth]{figures/sensitivity_nrmse.pdf}
    \caption{Horizon-averaged NRMSE.}
    \label{fig:supp-sens-nrmse}
\end{subfigure}
\hfill
\begin{subfigure}[b]{0.48\columnwidth}
    \centering
    \includegraphics[width=\linewidth]{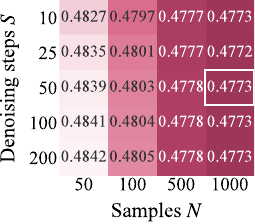}
    \caption{Horizon-averaged NMAE.}
    \label{fig:supp-sens-nmae}
\end{subfigure}
\caption{Sensitivity of \methodname on Dataset A to the diffusion inference
configuration. Darker colors indicate lower errors, and the outlined cells
mark the default setting ($S=50$, $N=1{,}000$).}
\label{fig:supp-full-sensitivity}
\end{figure}

Figure~\ref{fig:supp-full-sensitivity} reports the horizon-averaged NRMSE and
NMAE on Dataset A under different numbers of DDIM denoising steps $S$ and
inference samples $N$.

\begin{figure}[H]
\centering
\begin{subfigure}[b]{0.48\linewidth}
    \centering
    \includegraphics[width=\linewidth]{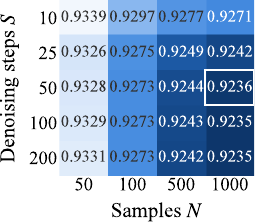}
    \caption{Horizon-averaged NRMSE.}
    \label{fig:supp-sens-nrmse-b}
\end{subfigure}
\hfill
\begin{subfigure}[b]{0.48\linewidth}
    \centering
    \includegraphics[width=\linewidth]{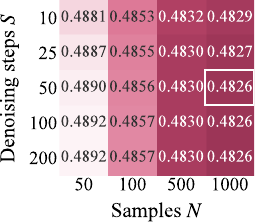}
    \caption{Horizon-averaged NMAE.}
    \label{fig:supp-sens-nmae-b}
\end{subfigure}
\caption{Sensitivity of \methodname on Dataset B to the diffusion inference
configuration. Darker colors indicate lower errors, and the outlined cells
mark the default setting ($S=50$, $N=1{,}000$).}
\label{fig:supp-full-sensitivity-b}
\end{figure}

Figure~\ref{fig:supp-full-sensitivity-b} shows a similar trend on Dataset B:
both NRMSE and NMAE improve as $N$ increases and remain stable across different
values of $S$, confirming robustness to the diffusion inference configuration.

\subsection{Alternative User-Graph Constructions}
\label{sec:supp-alt-graphs}

In \methodname, the edge-aware inter-user attention in Eq.~\eqref{eq:inter_user_update} of the main
paper is decoupled from how the offline user--user graph is built: it accepts
any neighbor set $\mathcal{N}(i)$ and edge feature vector $\mathbf{e}_{iv}$.
Our default construction in Section~\ref{sec:supp-offline-analysis} adopts a retrieve--rerank $k$NN design
aligned with two-stage candidate generation and ranking in large-scale
recommendation~\cite{covington2016deep} and meta-path similarity in
heterogeneous information networks~\cite{sun2011pathsim}. Specifically, RFM
cosine similarity retrieves a candidate pool $\mathcal{C}_i$ of training users
with comparable RFM profiles, and the seven behavioral meta-paths over POI,
temporal, and spatial contexts rerank those candidates.

To test whether the inter-user module depends on this specific construction, we
replace only the offline user--user graph $\mathcal{H}^{\mathrm{usr}}$ with two
alternatives while keeping the heterogeneous context encoder, Eq.~\eqref{eq:inter_user_update} of the
main paper, the diffusion head, and all training hyperparameters fixed: (1) a
TF-IDF graph~\cite{li2026uptrec} that computes user--user similarity from
inverse-document-frequency (IDF)-weighted context visits, and (2) a Resource
Allocation (RA) graph~\cite{delarue2024link} that scores shared behavioral
contexts inversely by context degree. We run end-to-end training and evaluation
on Dataset~B (1 million users) across all four prediction horizons (14, 30, 60,
and 90 days) under the same split and protocol as Section~\ref{sec:experiment-setup} of the main
paper.

\begin{table}[t]
\centering
\begingroup
\small
\setlength{\tabcolsep}{3pt}
\resizebox{\columnwidth}{!}{%
\begin{tabular}{@{}lcccccc@{}}
\toprule
\textbf{Graph} & \multicolumn{5}{c}{\textbf{NRMSE ($\downarrow$)}} & \textbf{Build Time} \\
\cmidrule(lr){2-6}
 & \textbf{14d} & \textbf{30d} & \textbf{60d} & \textbf{90d} & \textbf{Avg.} & (1M users) \\
\midrule
TF-IDF & 1.1288 & 0.9372 & 0.8356 & 0.8093 & 0.9277 & $\sim$8\,h \\
RA     & \textbf{1.1266} & 0.9358 & 0.8292 & 0.8059 & 0.9244 & $\sim$8\,h \\
Ours   & 1.1272 & \textbf{0.9347} & \textbf{0.8285} & \textbf{0.8037} & \textbf{0.9235} & $\sim$\textbf{20\,min} \\
\bottomrule
\end{tabular}
}
\endgroup
\caption{End-to-end NRMSE~($\downarrow$) across prediction horizons and offline
graph construction time on Dataset~B (1 million users) under alternative
user--user graphs. All variants share the same \methodname architecture and
training protocol; only the offline user--user graph is replaced. }
\label{tab:alt-graphs}
\end{table}

Table~\ref{tab:alt-graphs} reports the predictive accuracy and offline build
time of the three constructions. All three graphs yield close end-to-end NRMSE
across horizons: RA obtains the lowest 14-day NRMSE ($1.1266$), whereas our
default graph obtains the lowest error at 30, 60, and 90 days ($0.9347$,
$0.8285$, and $0.8037$) and the lowest four-horizon average ($0.9235$ vs.\
$0.9244$ for RA and $0.9277$ for TF-IDF). The spread across all three average
NRMSEs is within $0.0042$ ($0.45\%$). This narrow margin supports treating
Eq.~\eqref{eq:inter_user_update} of the main paper as a graph-agnostic module. The comparable accuracy
may partly arise from similarity in the retrieved neighbor distributions: the
mean pairwise discrepancy between the retrieved-neighbor feature distributions
across the three constructions is $0.883$, compared with $1.575$ between those
neighborhoods and randomly sampled users (lower values indicate closer feature
distributions). Although the three weighting schemes score shared contexts
differently, they retrieve neighbor sets with similar feature profiles for
inter-user aggregation.

The main practical difference lies in offline construction cost at million-user
scale. On Dataset~B, both TF-IDF and RA require approximately 8 hours to build
the user--user graph because they match behavioral contexts exhaustively across
users. By contrast, our retrieve--rerank construction restricts meta-path
scoring to the top-$J$ RFM-similar candidates in $\mathcal{C}_i$ and finishes
in approximately 20 minutes on the same 1-million-user dataset. Eq.~\eqref{eq:inter_user_update} of the
main paper therefore accommodates alternative user graphs with minor accuracy
differences, while our two-stage retrieve--rerank construction offers an
efficient default for million-scale ride-hailing platforms.